\documentclass[10pt,twocolumn,letterpaper]{article}
\usepackage[pagenumbers]{cvpr}
\usepackage{float}
\usepackage{dblfloatfix}
\usepackage{placeins}
\usepackage{longtable}[=v4.13]
\usepackage{microtype}
\usepackage[pagebackref,breaklinks,colorlinks]{hyperref}
\title{From Events to Places: Learning to Localize with Events in RGB Maps}
\author{
  Xingyu Shao$^{1}$\quad Mengfan He$^{1}$\quad Chao Chen$^{1}$\quad Liangzheng Sun$^{2}$\quad Yongzhao Sun$^{1}$\quad Ziyang Meng$^{1}$\\[3pt]
  $^{1}$Tsinghua University\quad $^{2}$Beijing Information Science and Technology University
}
\hypersetup{pdftitle={From Events to Places: Learning to Localize with Events in RGB Maps},pdfauthor={Xingyu Shao, Mengfan He, Chao Chen, Liangzheng Sun, Yongzhao Sun, Ziyang Meng}}

\begin{document}
\setlength{\floatsep}{7pt plus 1pt minus 1pt}
\setlength{\textfloatsep}{8pt plus 1pt minus 1pt}
\setlength{\dbltextfloatsep}{8pt plus 1pt minus 1pt}
\maketitle
\raggedbottom
\setlength{\abovedisplayskip}{6pt plus 2pt minus 2pt}
\setlength{\belowdisplayskip}{6pt plus 2pt minus 2pt}
\setlength{\abovedisplayshortskip}{0pt plus 2pt}
\setlength{\belowdisplayshortskip}{4pt plus 1pt minus 1pt}
\suppressfloats[t]
\begin{abstract}
Visual place recognition (VPR) relocalizes robots in previously mapped environments. Event cameras capture brightness changes under low light and rapid motion, when conventional images can lose scene detail. Searching visible-light RGB maps with events requires preserving shared structures that distinguish places. We introduce the first shared-template aggregation method driven by place-supervised patch matching for cross-modal place recognition. Place labels train local features to favor cross-modal matches that distinguish locations. These features guide shared templates to select and pool content independently in each modality, allowing event queries to search a precomputed RGB map. We further propose a local reranker that uses event--RGB correspondences to distinguish candidates with similar aggregated content. We also establish a benchmark spanning twelve query conditions on Brisbane, ViViD++, and NSAVP, with a held-out-route evaluation. With reranking, our system improves Recall@1 (R@1) by 13.64 percentage points on Brisbane and 17.01 on NSAVP over adapted SelaVPR++, and by 32.01 on ViViD++ over adapted Pair-VPR.
\end{abstract}

\begin{figure}[t]
\centering
\includegraphics[width=0.78\columnwidth]{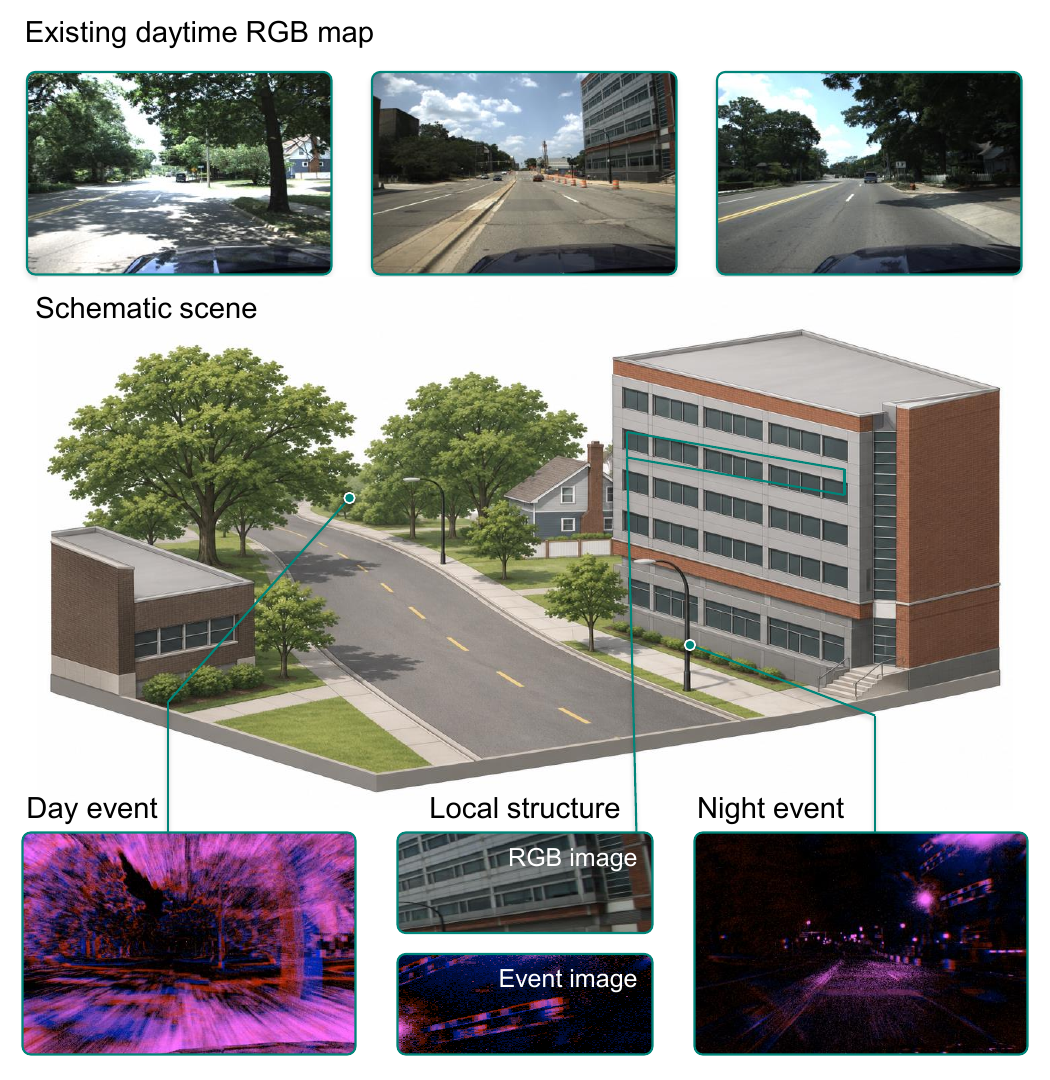}
\caption{Daytime and nighttime event queries search a daytime RGB map. NSAVP~\cite{carmichael2024nsavp} observations show shared building-window structure in the RGB and event crops. The schematic street scene relates these observations to their scene locations.}
\label{fig:opening}
\end{figure}

\section{Introduction}
\label{sec:introduction}

Robots use visual place recognition (VPR) to relocalize and close loops when they revisit a mapped environment~\cite{garg2021where,schubert2024tutorial}. A map of visible-light RGB images records the appearance of places encountered during an earlier visit. Low light reduces visibility in RGB images, and rapid motion can blur the details needed for recognition. Event cameras respond asynchronously to brightness changes at individual pixels and capture fast motion over a wide dynamic range~\cite{gallego2020survey}. Matching event observations to an existing RGB map therefore lets a robot use event sensing while reusing the map~\cite{ji2023crossmodal}.

RGB images record intensity and texture, whereas events record brightness changes shaped by scene contrast and camera motion. This difference persists even when both observations are acquired in daylight. Changes in illumination or viewpoint between visits can further alter their shared content (Fig.~\ref{fig:opening}). Meanwhile, similar scene structures recur at different places. Successful retrieval therefore requires a representation that preserves what the two sensors observe in common while retaining the distinctions needed to identify a particular location.

Local event--image matching can identify structures visible in both modalities~\cite{polizzi2026realm}, while image-based VPR learns to aggregate regions that distinguish places across visits~\cite{izquierdo2024salad,alibey2024boq}. For retrieval, the question is which of these matches can distinguish places. A structure can match well across sensors yet occur at many locations, while a distinctive region in an RGB image may contribute little to an event observation. This makes the value of shared content depend on its ability to distinguish the correct place from competing locations in the map.

We address this problem by making local place discrimination guide the content preserved for cross-modal retrieval. Our place-discriminative content aggregation uses shared templates to organize event and RGB observations into comparable descriptions of local scene content. Place supervision teaches the features used for content selection to favor matches that distinguish the correct location, so that place-supervised local matching shapes the map representation itself. The resulting descriptors can be computed independently, allowing an event query to search a precomputed RGB map. Among the retrieved candidates, shared structures can produce similar aggregated content at different places. The local reranker then compares the query with each retrieved reference. It uses the pattern of event--RGB matches to distinguish references that depict the same place from those with similar appearance, and adjusts the retrieval score accordingly.

We establish a benchmark for event-to-RGB place recognition using observations from Brisbane~\cite{fischer2020event}, ViViD++~\cite{lee2022vivid}, and NSAVP~\cite{carmichael2024nsavp}. Our geographic splits, daytime RGB maps, and common evaluation protocol cover twelve query conditions, together with transfer to a held-out route. Across the three datasets, our complete system achieves 24.11\%, 82.67\%, and 89.34\% Recall@1 (R@1), respectively. On the held-out NSAVP route it reaches 97.34\% without further training or model selection. Aggregation, supervision, and local-match analyses examine how content selection and candidate comparison contribute to these results.

Our main contributions are:
\begin{itemize}
  \item We introduce the first shared-template aggregation method driven by place-supervised patch matching for cross-modal place recognition. By learning which cross-modal matches distinguish places, the method makes content selection sensitive to both shared structure and place identity, producing independently searchable event and RGB descriptors.
  \item We develop correspondence-based place verification to distinguish locations with similar aggregated content. By learning to assess candidate-specific event--RGB correspondences, our reranker turns cross-modal matches into place-level decisions that refine the initial map retrieval.
  \item We establish a benchmark spanning three datasets and twelve query conditions, with an additional held-out-route evaluation. Our complete system improves R@1 over adapted SelaVPR++ by 13.64 percentage points on Brisbane and 17.01 on NSAVP, and over adapted Pair-VPR by 32.01 points on ViViD++.
\end{itemize}

\section{Related Work}
\label{sec:related}
\subsection{Event-Based Place Recognition}
Event representations include time surfaces~\cite{sironi2018hats}, learned grids~\cite{gehrig2019est}, or reconstructed images~\cite{rebecq2019e2vid}. Temporal-window ensembles~\cite{fischer2020event} and ensembles of reconstructions, extractors and temporal resolutions~\cite{joseph2026ensemble} exploit complementary observations. Voxel descriptors and spiking networks learn retrieval representations directly~\cite{kong2022eventvpr,liu2026spike}. Image--event fusion~\cite{hou2023fefusion} and geometric verification of local event matches~\cite{hines2026eventgem} further support recognition across visits.

RGB-map retrieval must relate events to image content. Cross-modal transfer adapts visual representations for event recognition~\cite{wu2023eventclip,zhou2024eventbind,Zheng_2024_CVPR}. Ji et al.~\cite{ji2023crossmodal} learn event/image retrieval branches and a cross-modal fusion classifier. REALM~\cite{polizzi2026realm} aligns events with RGB foundation features, enabling image-trained decoders to find cross-modal correspondences. We use place discrimination to determine which shared content should enter map representations and candidate comparison.

\subsection{Learning Place Representations}
Place descriptors aggregate local features through pooling or residual encoding~\cite{radenovic2019gem,arandjelovic2018netvlad}, or learned spatial mixing~\cite{alibey2023mixvpr}. Content selection uses contextual regional weights~\cite{kim2017crn}, optimal-transport assignments to clusters or a discard bin~\cite{izquierdo2024salad}, and shared queries or competing slots~\cite{alibey2024boq,zong2026cosdi}. Patch embeddings support both global retrieval and local comparison~\cite{Phan_2022_ACCV}. Saliency guides feature aggregation for image--point-cloud retrieval~\cite{li2025saliency}, while shared queries support multimodal aerial--ground retrieval~\cite{xu2026magvlaq} and language-guided VPR~\cite{song2026dialogue}.

Supervision determines the variations these descriptors preserve. Street imagery captures changes across cities, visits and views~\cite{warburg2020msls,alibey2022gsv,sattler2018bench}. CosPlace defines position-and-heading classes~\cite{berton2022cosplace}. EigenPlaces groups views toward a common scene point~\cite{berton2023eigenplaces}. Image-to-region targets and graded pair similarities model shared content~\cite{ge2020sfrs,leyva2023gcl}. Pretrained features~\cite{oquab2024dinov2} permit training-free aggregation~\cite{keetha2024anyloc} or VPR adaptation~\cite{lu2024crica}.

Local supervision connects matching and aggregation. SelaVPR jointly trains global descriptors and local matches~\cite{lu2024sela}. FoL aligns extraction/aggregation attention and derives pseudo-correspondences from aggregation assignments~\cite{wang2025fol}. Image--point-cloud retrieval uses projected pixel correspondences and view overlap~\cite{yao2025monocular}, or sparse patch--point alignment with shared optimal-transport aggregation~\cite{warrier2026crossweave}. For event-to-RGB retrieval, patch matches can recur at different places. We therefore supervise patch matching with place labels and use the learned features to select content through shared templates.

\subsection{Local Evidence for Place Recognition}
Local comparison distinguishes globally similar candidates. Features~\cite{detone2018superpoint,dusmanu2019d2,Potje_2024_CVPR} and learned matchers~\cite{sarlin2020superglue,sun2021loftr,lindenberger2023lightglue,Wang_2024_CVPR,Edstedt_2024_CVPR} find correspondences for localization~\cite{sarlin2019hfnet} and retrieval verification~\cite{Sferrazza_2025_CVPR}. Regional descriptors preserve candidate-level detail~\cite{cao2020delg,hausler2021patch,wang2022transvpr}. Learned scorers use dense correlations~\cite{lee2022cvnet}, match strengths/positions~\cite{zhu2023r2former}, or pair classification~\cite{hausler2025pair}. High-precision global descriptors can refine binary retrieval~\cite{lu2026selaplus}. Our reranker uses event--RGB matches to refine the scores of candidates with similar global descriptors.

\section{Method}
\label{sec:method}

\begin{figure*}[!tb]
\centering
\includegraphics[width=\textwidth]{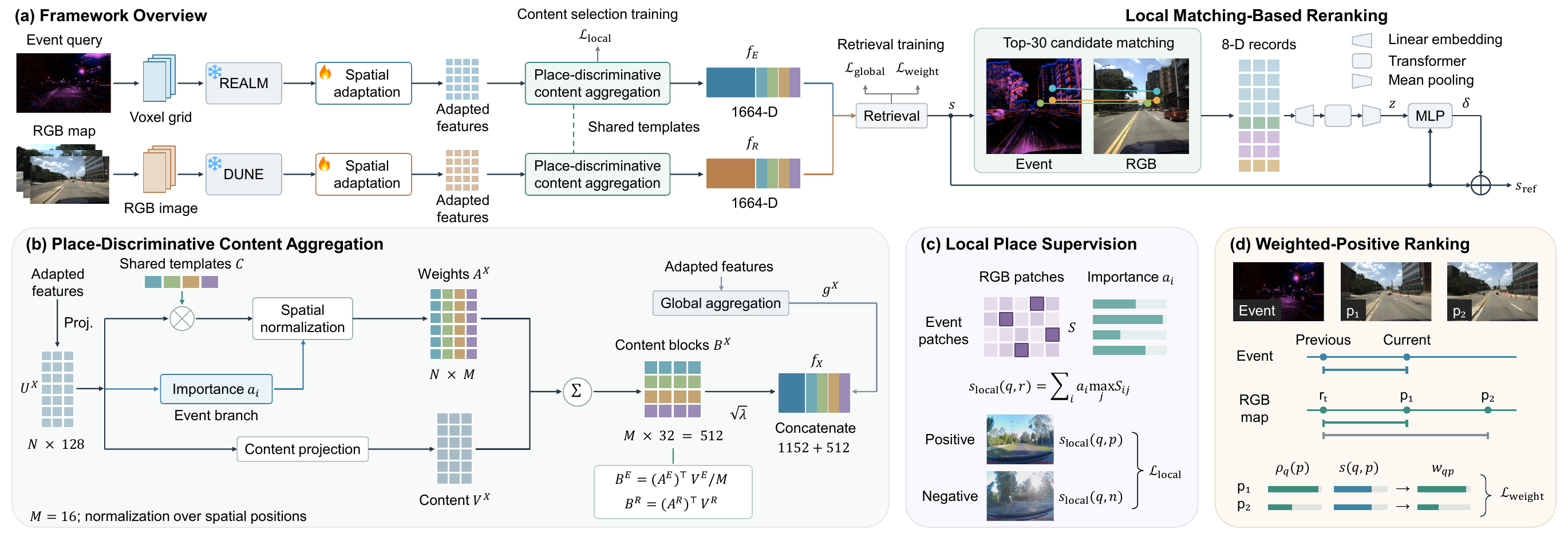}
\caption{Event-to-RGB place recognition. (a) Independently encoded descriptors retrieve 30 RGB candidates. For each candidate, a linear embedding, Transformer and mean pooling summarize eight-dimensional correspondence records as $z$. The MLP combines $z$ with retrieval score $s$ to predict the correction $\delta$, giving $s_{\mathrm{ref}}=s+\delta$. Gray arrows mark training objectives: $\mathcal L_{\mathrm{local}}$ trains the local features of both modalities and the event importance used for content selection, while $\mathcal L_{\mathrm{global}}$ and $\mathcal L_{\mathrm{weight}}$ supervise retrieval. (b) Shared templates $C$ use local features $U^X$ and event importance $a_i$ to pool content $V^X$ into $B^X$. Concatenating global features $g^X$ with the content scaled by $\sqrt{\lambda}$ gives $f_X$ for $X\in\{E,R\}$. (c) Patch similarities $S$ and event importance give local matching scores for geographic positives and negatives. (d) We compare GNSS travel distances between event queries $q_t$ and $q_{t+1}=q$ with those from RGB reference $r_t$ to alternatives $p_1,p_2$ to compute $\rho_q(p)$. Together with retrieval scores $s(q,p)$, these values give the positive weights $w_{qp}$ used in $\mathcal L_{\mathrm{weight}}$.}
\label{fig:method}
\end{figure*}

\subsection{Framework Overview}
Figure~\ref{fig:method}(a) shows how an event query searches an RGB map. Frozen REALM~\cite{polizzi2026realm} encodes five-channel signed voxel grids from 100\,ms event windows, and frozen DUNE~\cite{sariyildiz2025dune} encodes the RGB references. Residual spatial adapters use neighboring patches to adapt both streams for place recognition. The adapters use modality-specific projections and spatial kernels and share an output projection. At $448\times448$, each stream yields a $32\times32$ grid of 768-dimensional patch features ($N=1024$ positions). The aggregation in Fig.~\ref{fig:method}(b) turns these features into an event descriptor $f_E(q)$ for query $q$ and a precomputed RGB descriptor $f_R(r)$ for each geotagged reference $r$. We retrieve the thirty references with the highest inner-product scores:
\begin{equation}
s(q,r)=f_E(q)^\top f_R(r).
\label{eq:retrieval_score}
\end{equation}
Candidates with similar global descriptors may depict different places. We therefore use local correspondences between the event query and each retrieved RGB reference to refine its retrieval score (see the right side of Fig.~\ref{fig:method}(a) and Sec.~\ref{sec:reranking}). During training, the global loss learns to rank geographic positives above negatives. Local place supervision (Fig.~\ref{fig:method}(c)) trains the patch features and event importance used for content selection, and weighted-positive ranking (Fig.~\ref{fig:method}(d)) sets each geographic positive's contribution to retrieval training. We train the reranker after freezing the trained retriever.

\subsection{Place-Discriminative Content Aggregation}
\label{sec:content}
\paragraph{Local features and content.}
To select place-discriminative content, we reuse locally supervised features. Layer normalization, modality-specific projection and $L_2$ normalization map adapted patches to $u_i^E,u_j^R\in\mathbb R^{128}$. From these local features, separate modality-specific $128\rightarrow32$ projections and $L_2$ normalization yield $v_i^E,v_j^R\in\mathbb R^{32}$. Aggregation gradients flow through both projections. $U^X,V^X$ stack these vectors as rows, for $X\in\{E,R\}$ (Fig.~\ref{fig:method}(b)).

\paragraph{Template-conditioned readout.}
Both modalities use the same $M=16$ learnable unit-length templates $c_m$ to select comparable content independently. They lie in the local feature space and form the rows $c_m^\top$ of $C$. Event importance is $a_i=\operatorname{softmax}_i(h(u_i^E))$, with learned scalar linear projection $h$ and softmax over patches. Template $m$ reads each observation using
\begin{equation}
\begin{aligned}
\alpha_{im}
&=\frac{a_i\exp((u_i^E)^\top c_m/\tau_c)}
{\sum_{t=1}^N a_t\exp((u_t^E)^\top c_m/\tau_c)},\\
\beta_{jm}
&=\frac{\exp((u_j^R)^\top c_m/\tau_c)}
{\sum_{t=1}^N\exp((u_t^R)^\top c_m/\tau_c)},
\end{aligned}
\label{eq:readout_weights}
\end{equation}
with temperature $\tau_c=0.05$. Both sets of readout weights normalize over spatial positions, with event weights also incorporating importance. The content blocks are
\begin{equation}
b_m^E=\frac{1}{M}\sum_{i=1}^N\alpha_{im}v_i^E,
\qquad
b_m^R=\sum_{j=1}^N\beta_{jm}v_j^R.
\label{eq:content_blocks}
\end{equation}
In Fig.~\ref{fig:method}(b), $A^E=[\alpha_{im}]$, $A^R=[\beta_{jm}]$, and $B^X$ has rows $(b_m^X)^\top$. Each branch produces 512 content dimensions. The factor $1/M$ scales the event contribution across templates.

\paragraph{Independently indexable descriptor.}
To complement template-selected content with a global feature summary, a SALAD-style head~\cite{izquierdo2024salad} aggregates adapted features into $g^E,g^R\in\mathbb R^{1152}$. Concatenation yields
\begin{equation}
f_X=[g^X;\sqrt{\lambda}\,b_1^X;\ldots;
\sqrt{\lambda}\,b_M^X],\quad X\in\{E,R\},
\label{eq:descriptor}
\end{equation}
where $\lambda\in(0,1)$ is a learned sigmoid-parameterized scalar. The 1664-dimensional descriptor is used without further whole-vector normalization.

\subsection{Local Place Supervision}
\label{sec:learning}
A patch match can be strong even if the matched structure recurs at different locations. We therefore train the local features used by the templates to give higher matching scores to geographic positives than to competing references. Events capture a subset of the structures visible in RGB, so we match each event patch to its best RGB match and weight it by its importance (Fig.~\ref{fig:method}(c)). With $S_{ij}=(u_i^E)^\top u_j^R$, the local score is
\begin{equation}
s_{\mathrm{local}}(q,r)=\sum_{i=1}^N a_i
\max_j S_{ij}.
\label{eq:local_score}
\end{equation}
Each training acquisition pair contains an event-query sequence and an RGB-reference sequence. For each query $q$, we use nonempty sets of geographic positives $P_q$ and negatives $N_q$ from its acquisition pair. GNSS distance defines positives within 10\,m and negatives beyond 35\,m. References in neither set are excluded from training negatives because views may overlap. Local supervision selects up to four positives $\widehat P_q$ and sixteen negatives $\widehat N_q$ by current retrieval scores within each set, holding selected references fixed during differentiation.

\paragraph{Retrieval and local objectives.}
Following contrastive learning~\cite{khosla2020supcon}, for pair score $t$ and positive/negative sets $P,N$, define
\begin{equation}
C_q(t;P,N)=
-\log\frac{\sum_{p\in P}\exp(t(q,p)/\tau)}
{\sum_{r\in P\cup N}\exp(t(q,r)/\tau)},
\label{eq:set_loss}
\end{equation}
with temperature $\tau=0.07$. We divide the loss $C_q(t;P,N)$ by its value when all pairs have the same score, $Z(P,N)=\log((|P|+|N|)/|P|)$, to account for different set sizes. Thus, $\mathcal L_{\mathrm{global}}(q)=C_q(s;P_q,N_q)/Z(P_q,N_q)$ and $\mathcal L_{\mathrm{local}}(q)=C_q(s_{\mathrm{local}};\widehat P_q,\widehat N_q)/Z(\widehat P_q,\widehat N_q)$.

\begin{table*}[!tb]
\centering
\small
\renewcommand{\arraystretch}{0.88}
\caption{Event-to-RGB retrieval on daytime maps, with recall (\%) over all queries. $D$ is descriptor dimension. SelaVPR++ uses a 512-bit code. $^{\ast}$ marks event-side adaptation; E2VID rows use reconstructed event images. $^{\dagger}$ also fine-tunes the pair-scoring MLP. Independent K/V uses separate selection features (Sec.~\ref{sec:experiments}). Reranking uses the top 30. Bold marks best results per stage. Underline marks second-best retrieval results.}
\label{tab:main}
\begin{tabular}{lrrrrrrr}
\toprule
& & \multicolumn{2}{c}{Brisbane} & \multicolumn{2}{c}{ViViD++} & \multicolumn{2}{c}{NSAVP} \\
\cmidrule(lr){3-4}\cmidrule(lr){5-6}\cmidrule(lr){7-8}
Method & $D$ & R@1 & R@5 & R@1 & R@5 & R@1 & R@5 \\
\midrule
\multicolumn{8}{l}{Retrieval + rerank} \\
Pair-VPR$^{\dagger}$ & 512
& 3.80 & 15.48 & 50.66 & 82.23 & 68.81 & 77.71 \\
SelaVPR++$^{\ast}$ & 512\,bits
& 10.47 & 25.55 & 35.83 & 71.66 & 72.33 & 82.64 \\
FoL$^{\ast}$ & 8448
& 9.15 & 25.37 & 33.77 & 79.15 & 70.22 & 83.52 \\
Independent K/V + rerank & 1664
& \textbf{24.86} & 37.86 & 80.32 & 88.84 & 87.49 & 90.40 \\
Ours + rerank & 1664
& 24.11 & \textbf{40.10} & \textbf{82.67} & \textbf{89.72}
& \textbf{89.34} & \textbf{91.98} \\
\midrule
\multicolumn{8}{l}{Retrieval} \\
SALAD$^{\ast}$ & 8448 & 10.07 & 24.74 & 46.11 & 77.97 & 68.63 & \underline{81.94} \\
MegaLoc$^{\ast}$ & 8448 & 8.40 & 21.23 & 30.98 & 65.79 & 57.53 & 74.54 \\
BoQ$^{\ast}$ & 12288 & 10.24 & 24.97 & 40.09 & 77.83 & \textbf{71.98} & \textbf{84.41} \\
E2VID + SALAD$^{\ast}$ & 8448 & 6.73 & 18.87 & 34.07 & 72.69 & 69.34 & 75.51 \\
E2VID + MegaLoc$^{\ast}$ & 8448 & 5.47 & 15.77 & 28.93 & 62.56 & 64.67 & 72.78 \\
E2VID + BoQ$^{\ast}$ & 12288 & 5.64 & 16.00 & 27.90 & 67.69 & 70.13 & 76.21 \\
Ji et al.~\cite{ji2023crossmodal} & 32768 & 3.91 & 10.70 & 1.47 & 14.10 & 0.97 & 3.35 \\
Independent K/V & 1664 & \underline{14.56} & \underline{32.11} & \underline{57.56} & \underline{81.06} & 68.11 & 80.53 \\
Ours & 1664 & \textbf{14.90} & \textbf{33.66} & \textbf{60.06} & \textbf{84.58} & \underline{71.37} & 81.41 \\
\bottomrule
\end{tabular}
\end{table*}

\subsection{Weighted-Positive Ranking}
Several RGB references can fall within the positive radius of one query. To decide how much each positive should influence retrieval training, we combine its appearance score with how well it fits the distances traveled between neighboring observations, extending pair-weighted learning~\cite{wang2019multisim}. Figure~\ref{fig:method}(d) illustrates the distance-consistency weight $\rho_q(p)$ for a positive reference $p$.

Training chains follow consecutive sampled indices. Omitted training observations, non-increasing timestamps, and gaps above $\max(2\,\mathrm{s},3\Delta t_{\mathrm{med}})$ break continuity, where $\Delta t_{\mathrm{med}}$ is the stream's median positive sampling interval (a 2\,s cutoff applies if $\Delta t_{\mathrm{med}}$ is unavailable). Take up to two preceding and two following training observations in $q$'s continuous event segment. In the time-ordered chain $q_t$, $t=1,\ldots,L$, $t_0$ is $q$'s position ($q_{t_0}=q$), and $r_t\in P_{q_t}$ is a positive reference state. Cumulative GNSS travel distances $d_Q,d_R$ along the event and RGB segments give $\Delta_Q=d_Q(q_{t+1})-d_Q(q_t)$ and $\Delta_R=d_R(b)-d_R(a)$ for adjacent queries and reference states $a,b$. A chain-wide $\epsilon\in\{-1,+1\}$ permits either traversal direction. For same-segment references satisfying $\epsilon\Delta_R\geq0$, define
\begin{equation}
T_t^\epsilon(a,b)=\exp\left[-\frac{(\epsilon\Delta_R-\Delta_Q)^2}{2\sigma_d^2}\right],
\label{eq:distance_transition}
\end{equation}
where $\sigma_d=10\,\mathrm m$. We set $T_t^\epsilon(a,b)=0$ for other transitions.
Fixing the current reference to $r_{t_0}=p$, we sum the weights of all reference chains that pass through that candidate, over both traversal directions:
\begin{equation}
\rho_q(p)=
\sum_{\epsilon\in\{-1,+1\}}
\sum_{\substack{r_t\in P_{q_t}\\r_{t_0}=p}}
\frac{1}{2|P_{q_1}|}
\prod_{t=1}^{L-1}T_t^\epsilon(r_t,r_{t+1}).
\label{eq:distance_weight}
\end{equation}
We evaluate the sum by forward--backward. If every chain over the full window has zero weight, we shorten the window to the longest contiguous subchain containing $q$ that admits a nonzero-weight path. A valid subchain must include at least one neighbor to provide a travel-distance comparison.

For a valid chain, the ranking weight combines distance consistency and appearance similarity. Without a valid chain, positives receive equal weight:

\begin{equation}
w_{qp}=\begin{cases}
\displaystyle\frac{\rho_q(p)\exp(s(q,p)/\tau)}
{\sum_{p'\in P_q}\rho_q(p')\exp(s(q,p')/\tau)}, & \text{valid chain},\\[6pt]
1/|P_q|, & \text{otherwise}.
\end{cases}
\label{eq:positive_weights}
\end{equation}
A sole positive receives weight one. Weights are uniform in epoch one, then recomputed from training retrieval scores before later epochs and fixed within each. Neighbors supply training targets. Inference uses one query. The loss is
\begin{equation}
\mathcal L_{\mathrm{weight}}(q)=
\sum_{p\in P_q}w_{qp}\log\left[1+\sum_{n\in N_q}
e^{[s(q,n)-s(q,p)]/\tau}\right].
\label{eq:weighted_loss}
\end{equation}
We minimize $\mathcal L_{\mathrm{global}}+0.25\mathcal L_{\mathrm{local}}+0.25\mathcal L_{\mathrm{weight}}$, averaging query losses within each acquisition pair and then giving pair means equal weight. Frozen encoders feed jointly learned adapters, aggregation heads, projections, templates, importance and mixing coefficient.

\subsection{Local Matching-Based Reranking}
\label{sec:reranking}
The reranker in Fig.~\ref{fig:method}(a) uses the pattern of matches between the query and each retrieved reference to refine the retrieval score. Frozen REALM~\cite{polizzi2026realm} descriptors give positive-cosine mutual nearest neighbors, retaining at most two per cell of an $8\times8$ event-image partition for spatial coverage. Each eight-dimensional record contains four endpoint coordinates normalized to $[0,1]$, matcher cosine similarity, each endpoint's margin over its next-best match, and a learned endpoint cosine similarity. The last uses reranker-specific modality projections of frozen, pre-adaptation encoder features.

An $8\rightarrow64$ linear embedding and two Transformer layers~\cite{vaswani2017attention} process the records jointly. Mean pooling over valid records gives $z(q,r)$, a candidate-specific summary of the correspondence evidence. An MLP combines $z$ with retrieval score $s$ to predict
\begin{equation}
\begin{aligned}
s_{\mathrm{ref}}(q,r)&=s(q,r)+\delta(q,r),\\
\delta(q,r)&=\operatorname{MLP}([z(q,r);s(q,r)]).
\end{aligned}
\label{eq:reranking}
\end{equation}
For pairs without valid matches, we set $\delta(q,r)=0$.

Training uses the frozen retriever's top thirty candidates plus up to four absent geographic positives. Place labels define positives and negatives for $C_q$ on refined scores, omitting exclusion-band references. We average query losses within each acquisition pair, then average the pair means. Endpoint normalization and projections, embedding, Transformer and MLP are updated, while the retriever and matcher stay frozen. At inference, we rerank only the thirty references returned by the retriever.

\section{Experiments}
\label{sec:experiments}

\begin{table*}[!tb]
\centering
\small
\setlength{\tabcolsep}{4.6pt}
\caption{R@1 (\%) by query condition. Notation follows Table~\ref{tab:main}. The first four methods rerank their top 30. Bold and underline mark the best and second-best results per row.}
\label{tab:conditions}
\begin{tabular}{lrrrrrrrrr}
	\toprule
	Query condition & Pair-VPR$^{\dagger}$ & SelaVPR++$^{\ast}$ & FoL$^{\ast}$ & Ours + rerank & SALAD$^{\ast}$ & MegaLoc$^{\ast}$ & BoQ$^{\ast}$ & Independent K/V & Ours\\
	\midrule
	\multicolumn{10}{l}{Brisbane} \\
	Day & 8.62 & 27.59 & 22.70 & \textbf{70.98} & 25.00 & 20.40 & 27.01 & \underline{41.38} & 38.79\\
	Morning & 2.35 & 9.97 & 6.45 & \textbf{29.33} & 5.28 & 9.68 & 9.97 & 14.96 & \underline{16.42}\\
	Sunrise & 3.98 & 6.53 & 4.26 & \textbf{12.22} & 8.81 & 2.56 & 5.11 & \underline{10.23} & 9.66\\
	Sunset & 2.06 & 3.82 & \textbf{7.06} & 3.82 & 5.59 & \underline{6.76} & 5.29 & 4.41 & 5.88\\
	Night & 1.96 & 4.48 & \underline{5.32} & 4.48 & \textbf{5.60} & 2.80 & 3.92 & 1.96 & 3.92\\
	\midrule
	\multicolumn{10}{l}{ViViD++} \\
	Day1 & 61.11 & 38.89 & 39.44 & \textbf{91.67} & 54.44 & 34.44 & 46.67 & 61.11 & \underline{70.00}\\
	Day2 & 52.63 & 35.09 & 36.26 & \textbf{90.06} & 50.88 & 38.01 & 39.18 & 60.23 & \underline{60.82}\\
	Evening & 44.38 & 26.88 & 25.62 & \textbf{80.63} & 45.00 & 30.00 & 31.87 & 60.62 & \underline{61.25}\\
	Night & 43.53 & 41.76 & 32.94 & \textbf{67.65} & 33.53 & 21.18 & 41.76 & \underline{48.24} & 47.65\\
	\midrule
	\multicolumn{10}{l}{NSAVP R0} \\
	Afternoon & 93.32 & 94.65 & 89.84 & \textbf{100.00} & 93.58 & 79.95 & 94.39 & \underline{96.52} & 95.72\\
	Sunset & 86.65 & 89.79 & 86.13 & \textbf{99.21} & 82.72 & 78.27 & \underline{90.05} & 82.46 & 86.39\\
	Night & 26.65 & 32.72 & \underline{34.83} & \textbf{68.87} & 29.82 & 14.51 & 31.66 & 25.59 & 32.19\\
	\bottomrule
\end{tabular}
\end{table*}

\subsection{Experimental Setup}
\paragraph{Data and evaluation.}
We evaluate on Brisbane~\cite{fischer2020event}, ViViD++~\cite{lee2022vivid}, and NSAVP~\cite{carmichael2024nsavp}, with geographically separated training/test regions. Queries in each dataset search one daytime RGB map: Brisbane daytime, ViViD++ Day1, or NSAVP afternoon. The datasets span five, four and three query conditions, including day and night. A reference is correct within 10\,m, incorporating localization/timing uncertainty for ViViD++. R@$K$ is the percentage of all test queries with a correct reference in the first $K$ results. References excluded from training negatives remain in the test map at their original ranks. NSAVP Route 0 (R0) supplies the main training and test regions. We evaluate the R0-trained models on Route 1 (R1) without retraining or selecting models on R1. Supplementary Section~\ref{sec:supp_protocol} gives sizes and geographic criteria.

\paragraph{Training.}
We train the retriever for ten epochs and then train the reranker for ten epochs with the retriever frozen. Both use AdamW~\cite{loshchilov2019adamw} (learning rate $10^{-4}$, weight decay $10^{-4}$, batch size 32).

\paragraph{Compared methods.}
Image-based VPR methods SALAD~\cite{izquierdo2024salad}, MegaLoc~\cite{berton2025megaloc}, BoQ~\cite{alibey2024boq}, Pair-VPR~\cite{hausler2025pair}, SelaVPR++~\cite{lu2026selaplus} and FoL~\cite{wang2025fol} use three-channel polarity log-count images from 100\,ms event windows. RGB branches remain frozen to preserve pretrained representations. SALAD, MegaLoc and BoQ learn residual event-descriptor mappings; their E2VID~\cite{rebecq2019e2vid} variants instead reconstruct the same windows, resetting recurrent state per query, with unchanged adaptation. Pair-VPR also fine-tunes its original pair-scoring MLP; SelaVPR++ adapts binary and floating-point features; FoL adapts global and local descriptors. Pair-VPR, SelaVPR++ and FoL rerank thirty candidates using pair scores, floating-point distances and local-match counts, respectively. We also reimplement Ji et al.~\cite{ji2023crossmodal} using approximate distance maps and descriptor retrieval. All compared methods use the same queries, RGB maps and geographic correctness criteria within each evaluation.

\paragraph{Aggregation controls.}
Matched-backbone controls use frozen REALM/DUNE and 1664-dimensional output. Matched SALAD uses SALAD-style aggregation. Independent K/V projects keys and values separately from the locally supervised features and omits event importance in readout. Its reranker learns from its own candidates.

\begin{figure*}[!tb]
\centering
\includegraphics[width=0.80\textwidth]{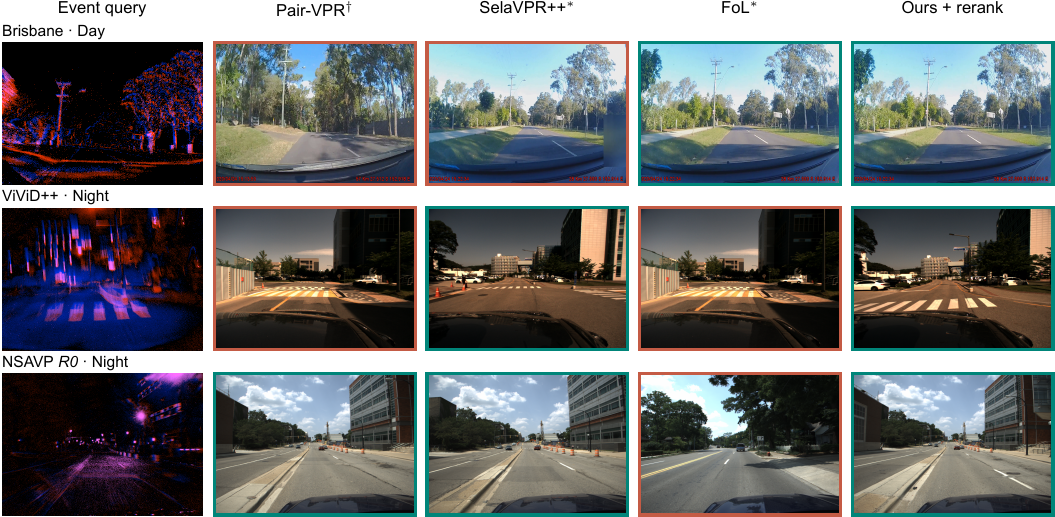}
\caption{Top-ranked daytime RGB references. Pair-VPR, SelaVPR++, FoL and our complete system rerank their own thirty candidates. Green/red borders denote geographically correct/incorrect references. On Brisbane, SelaVPR++ ranks a reference outside the geographic correctness threshold first. Notation follows Table~\ref{tab:main}.}
\label{fig:qualitative}
\end{figure*}
\begin{figure}[!htbp]
\centering
\includegraphics[width=0.76\columnwidth]{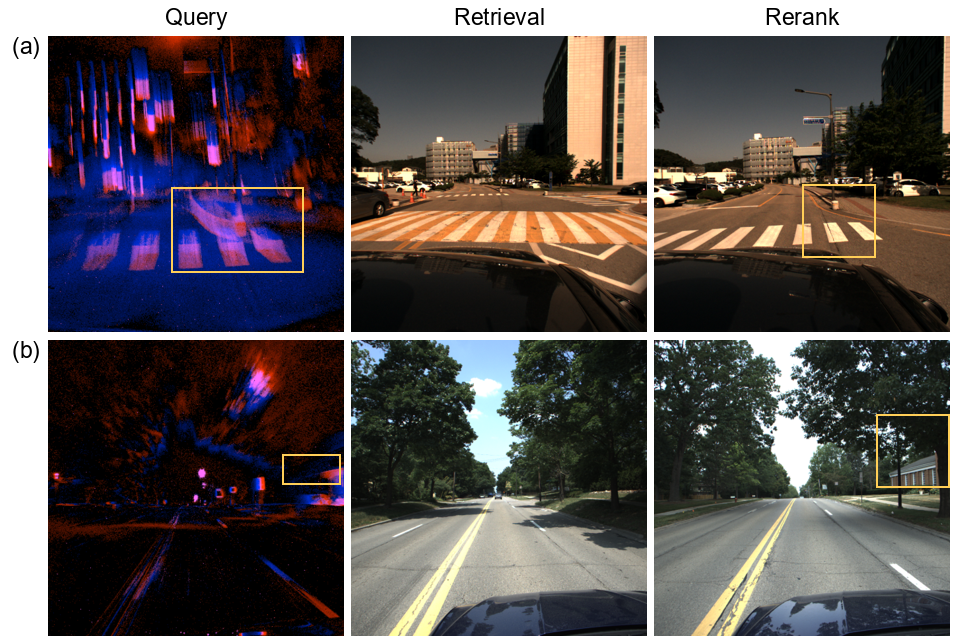}
\caption{Top-ranked RGB references before and after reranking on (a) ViViD++ and (b) NSAVP. Boxes mark corresponding query and reference regions. The region-removal analysis in Section~\ref{sec:design_results} tests how matches in these regions affect the candidate ranking.}
\label{fig:rerank_cases}
\end{figure}

\begin{figure*}[!tb]
\centering
\includegraphics[width=0.78\textwidth]{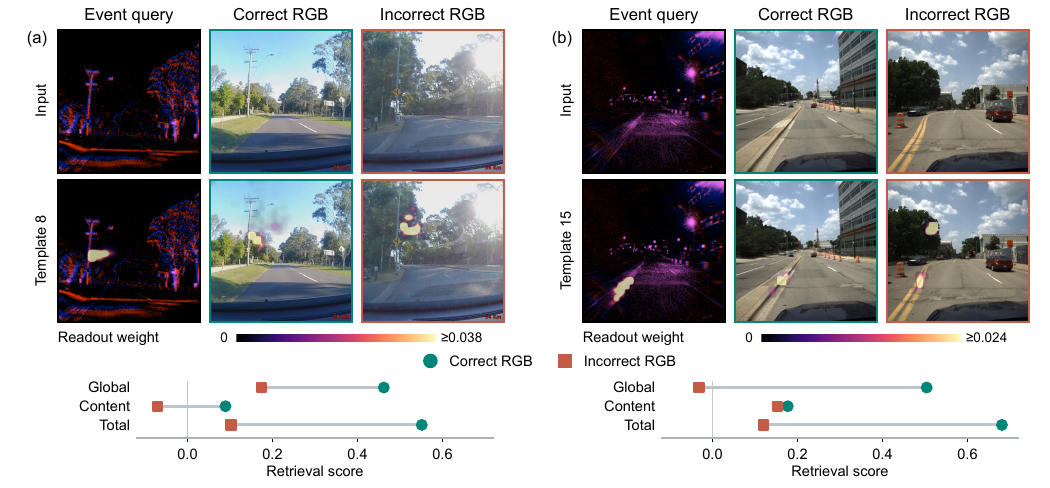}
\caption{Template readout on (a) daytime Brisbane and (b) nighttime NSAVP R0. Incorrect RGB references come from adapted BoQ. Lower-row weight overlays share the indicated capped scale within each case. Plots decompose scores as in Eq.~\eqref{eq:score_decomposition}.}
\label{fig:content_readout}
\end{figure*}

\begin{table}[!htbp]
\centering
\small
\setlength{\tabcolsep}{3.5pt}
\caption{Transfer from NSAVP Route 0 (R0) to Route 1 (R1). Models trained on R0 search 3831 RGB references for 1015 queries. Notation follows Table~\ref{tab:main}.}
\label{tab:transfer}
\setlength{\tabcolsep}{1.3pt}
\begin{tabular}{@{}lc@{\hspace{6pt}}lc@{}}
\toprule
\multicolumn{2}{c}{Retrieval + rerank} & \multicolumn{2}{c}{Retrieval} \\
Method & R@1 / R@5 & Method & R@1 / R@5\\
\midrule
Pair-VPR$^{\dagger}$ & 84.93 / 89.46 & SALAD$^{\ast}$ & 84.43 / 94.29\\
SelaVPR++$^{\ast}$ & 89.75 / 95.37 & MegaLoc$^{\ast}$ & 74.68 / 89.56\\
FoL$^{\ast}$ & 86.60 / 94.19 & BoQ$^{\ast}$ & \textbf{88.77} / \textbf{96.06}\\
\shortstack[l]{Independent K/V\\+ rerank} & 96.95 / \textbf{97.73} & Ji et al.~\cite{ji2023crossmodal} & 0.39 / 0.89\\
Ours + rerank & \textbf{97.34} / \textbf{97.73} & Independent K/V & 85.62 / 94.19\\
 &  & Ours & \underline{88.47} / \underline{94.98}\\
\bottomrule
\end{tabular}
\end{table}

\begin{table}[!htbp]
\centering
\small
\setlength{\tabcolsep}{1.7pt}
\caption{Matched backbones and 1664-dimensional retrieval heads (R@1/R@5, \%). Ours denotes our retrieval head. R1 results use models trained on R0. Bold/underline mark best/second-best results per metric in each row.}
\label{tab:design}
\begin{tabular}{@{}lccc@{}}
\toprule
Dataset & Matched SALAD & Independent K/V & Ours \\
\midrule
Brisbane & 13.58 / \underline{32.45} & \underline{14.56} / 32.11 & \textbf{14.90} / \textbf{33.66} \\
ViViD++ & 53.60 / 79.30 & \underline{57.56} / \underline{81.06} & \textbf{60.06} / \textbf{84.58} \\
NSAVP R0 & 64.05 / 76.48 & \underline{68.11} / \underline{80.53} & \textbf{71.37} / \textbf{81.41} \\
NSAVP R1 & 83.74 / 92.71 & \underline{85.62} / \underline{94.19} & \textbf{88.47} / \textbf{94.98} \\
\bottomrule
\end{tabular}
\end{table}
\begin{table}[!htbp]
\centering
\small
\setlength{\tabcolsep}{2.6pt}
\caption{Retrieval supervision (R@1/R@5, \%). Ours and Uniform retain all three losses. Ours uses distance and appearance weighting, and Uniform weights positives equally. Bold/underline mark best/second-best results per metric.}
\label{tab:learning}
\begin{tabular}{@{}lcccc@{}}
\toprule
Variant & Brisbane & ViViD++ & R0 & R1 \\
\midrule
w/o $\mathcal L_{\rm local}$ & \underline{14.96}/33.26 & \underline{58.88}/\underline{81.20} & 69.34/\underline{81.85} & 86.40/94.19 \\
w/o $\mathcal L_{\rm weight}$ & 13.35/32.34 & 57.86/79.74 & 67.58/79.12 & 84.93/93.20 \\
Uniform & \textbf{15.02}/\textbf{33.72} & 56.98/80.18 & \underline{71.19}/\textbf{82.38} & \underline{88.37}/\textbf{95.47} \\
Ours & 14.90/\underline{33.66} & \textbf{60.06}/\textbf{84.58} & \textbf{71.37}/81.41 & \textbf{88.47}/\underline{94.98} \\
\bottomrule
\end{tabular}
\end{table}
\begin{table}[!htbp]
\centering
\small
\setlength{\tabcolsep}{2pt}
\caption{Readout (R@1/R@30, \%). No importance omits readout importance. Separate proj. decouples selection and local supervision. R1 results use models trained on R0. Bold/underline mark best/second-best results per row and metric.}
\label{tab:readout}
\begin{tabular}{@{}lccc@{}}
\toprule
Dataset & No importance & Separate proj. & Ours \\
\midrule
Brisbane & \underline{14.90} / \underline{62.54} & \textbf{15.59} / 60.01 & \underline{14.90} / \textbf{62.66} \\
ViViD++ & \underline{59.47} / 93.54 & 59.32 / \underline{94.86} & \textbf{60.06} / \textbf{95.01} \\
NSAVP R0 & \textbf{71.37} / \underline{93.48} & \underline{67.75} / 91.01 & \textbf{71.37} / \textbf{93.57} \\
NSAVP R1 & \textbf{88.57} / \textbf{97.83} & 84.93 / \textbf{97.83} & \underline{88.47} / \textbf{97.83} \\
\bottomrule
\end{tabular}
\end{table}

\begin{table}[!htbp]
\centering
\small
\setlength{\tabcolsep}{3pt}
\caption{R@1 (\%) with the same retrieval top-30 candidates and retained REALM correspondences. Simple rules use match counts or matcher similarities; the learned reranker evaluates correspondence records. Bold marks the best result per dataset.}
\label{tab:rerank_scoring}
\begin{tabular}{lrrr}
\toprule
Scoring & Brisbane & ViViD++ & NSAVP R0 \\
\midrule
Retrieval & 14.90 & 60.06 & 71.37 \\
Match count & 17.32 & 71.37 & 88.72 \\
Similarity sum & 17.09 & 69.60 & 88.63 \\
Similarity mean & 7.94 & 29.52 & 69.43 \\
Learned reranker & \textbf{24.11} & \textbf{82.67} & \textbf{89.34} \\
\bottomrule
\end{tabular}
\end{table}

\subsection{Event-to-RGB Map Retrieval}
\label{sec:main_results}
Table~\ref{tab:main} compares recall against daytime RGB maps (R@10/R@30 in Supplementary Table~\ref{tab:supp_full}). Our complete system reaches 24.11\%, 82.67\%, and 89.34\% R@1 on Brisbane, ViViD++, and NSAVP, exceeding adapted SelaVPR++, Pair-VPR, and SelaVPR++ by 13.64, 32.01, and 17.01 points. Before reranking, our descriptors achieve the highest R@1 on Brisbane and ViViD++, perform close to BoQ on NSAVP, and exceed all three E2VID-based baselines in overall R@1 on every dataset.

With reranking, nighttime R@1 reaches 67.65\% on ViViD++ and 68.87\% on NSAVP R0 (Table~\ref{tab:conditions}). On Brisbane, we outperform adapted SelaVPR++ by 43.39 points during the day and 19.36 in the morning, and tie at 4.48\% at night. On NSAVP R0 before reranking, E2VID + BoQ leads in the afternoon (100\% versus 95.72\%), while our descriptors lead at night (32.19\% versus 20.32\%; Supplementary Table~\ref{tab:supp_e2vid}). Figure~\ref{fig:qualitative} shows retrieved examples. Supplementary Section~\ref{sec:supp_conditions} extends the condition-wise and cross-gallery results.

\subsection{Transfer to a New Route}
\label{sec:transfer_results}
We apply R0-trained models directly to the R1 map and queries (Table~\ref{tab:transfer}). Both routes were acquired in the afternoon. Our retrieval descriptors reach 88.47\% R@1 versus adapted BoQ's 88.77\%. Reranking raises our R@1 to 97.34\%, compared with 89.75\% for adapted SelaVPR++ with reranking.

\subsection{Ablation and Mechanism Analysis}
\label{sec:design_results}
With matched backbones and descriptor dimension (Table~\ref{tab:design}), our aggregation improves R@1 and R@5 over Matched SALAD and Independent K/V on all four evaluations. R@1 gains over Matched SALAD are 6.46 points on ViViD++ and 7.32 on NSAVP R0.

Local place supervision trains the features used for content selection (Table~\ref{tab:learning}). Removing local place supervision reduces R@1 on ViViD++ and both NSAVP routes, while removing weighted-positive ranking reduces it on all four evaluations. Ours versus Uniform separates the positive-weight assignment: on ViViD++, distance and appearance weighting raises R@1 from 56.98\% to 60.06\%.

Reusing locally supervised features for content selection (Table~\ref{tab:readout}) raises R@1 over Separate proj. by 0.74, 3.62 and 3.54 points on ViViD++, NSAVP R0 and R1, respectively. On Brisbane, the shared projection raises R@30 from 60.01\% to 62.66\%, increasing candidate coverage for reranking. Event importance improves R@1 on ViViD++ and R@30 on three evaluations.

To examine how template-selected content changes retrieval, we separate the score from Eq.~\eqref{eq:retrieval_score} into its global and content contributions:
\begin{equation}
s(q,r)=(g^E)^\top g^R+
\lambda\sum_{m=1}^M(b_m^E)^\top b_m^R.
\label{eq:score_decomposition}
\end{equation}
For each shared template, its content contribution compares patch content with the readout weights from the two observations:
\begin{equation}
(b_m^E)^\top b_m^R
=\frac{1}{M}\sum_{i,j}\alpha_{im}\beta_{jm}
(v_i^E)^\top v_j^R.
\label{eq:content_comparison}
\end{equation}
The Global, Content, and Total scores in Fig.~\ref{fig:content_readout} are the first term, the full second term, and their sum in Eq.~\eqref{eq:score_decomposition}. The overlays show where each template draws content from the event and RGB observations. Each branch pools independently. Retrieval compares the resulting content blocks for each shared template without matching individual patches. In both Fig.~\ref{fig:content_readout} cases, selected content widens the score separation between correct and visually similar incorrect references beyond the global term alone.

Table~\ref{tab:rerank_scoring} fixes the top 30 and the REALM matches retained after mutual nearest-neighbor matching and spatial filtering. Among the simple scoring rules, match count gives the highest R@1 on all three datasets. Our learned reranker improves on count by 6.79, 11.30 and 0.62 points on Brisbane, ViViD++ and NSAVP R0, respectively.

Figure~\ref{fig:rerank_cases} shows which matches affect two ranking decisions. In ViViD++, reranking moves the correct reference from ninth to first. Removing its 21 crossing and curb matches and rescoring only that reference drops it to third. In NSAVP, reranking places the correct reference ahead of the original top-ranked reference, a visually similar road. Removing four roofline matches from the correct reference reverses this order. Only one of 20 random removals of four matches from that reference does the same. In these cases, localized correspondences help distinguish the correct reference from similar candidates.

\subsection{Computational Cost}
\label{sec:deployment}
On an RTX 4090, retrieval takes about 16\,ms from prepared voxels and the full system takes 200\,ms. CPU voxel construction adds 11--64\,ms. Retrieval compares the encoded event query with precomputed RGB descriptors (1.38--5.53\,MiB per map). Matching and rescoring the top 30 account for most of the additional query time. The native RGB features used for this comparison also dominate the full map payload of 656--2621\,MiB. Peak GPU allocation rises from 0.83 to 2.53--2.54\,GiB (Supplementary Table~\ref{tab:cost}). Supplementary Fig.~\ref{fig:supp_budget} varies the reranking budget and descriptor dimension.

\section{Conclusion}
\label{sec:conclusion}
We propose an event-to-RGB place recognition method that uses local scene structure to search an existing RGB map. Place-supervised patch matching guides shared templates in building independently encoded descriptors, and local reranking uses candidate-specific correspondences to distinguish places with similar pooled content. Our benchmark spans three datasets and twelve query conditions. The proposed system outperforms adapted SelaVPR++ on Brisbane and NSAVP and adapted Pair-VPR on ViViD++, and reaches 97.34\% R@1 on an unseen NSAVP route without further training. Aggregation and match removal reveal how local structure informs both stages.

\section*{LLM Usage Statement}
We used OpenAI (ChatGPT / GPT) and DeepSeek to assist with manuscript drafting and revision, literature discovery, code development, and figure prototyping. Generative AI was also used to create a schematic illustration for Figure 1.
The authors reviewed and revised the resulting materials and take full responsibility for the submitted work.

\FloatBarrier
{
  \small
  \bibliographystyle{ieeenat_fullname}
  \bibliography{references}
}

\clearpage
\onecolumn
\raggedbottom
\appendix
\setcounter{table}{0}
\renewcommand{\thetable}{S\arabic{table}}
\renewcommand{\theHtable}{supp.\arabic{table}}
\section{Method Details}
\label{sec:method_details}

\subsection{Feature Adaptation and Aggregation}
The spatial adapter has a modality-specific $768\rightarrow128$ input projection, $3\times3$ and $5\times5$ depthwise convolutions, and $1\times1$ mixing. Its shared $128\rightarrow768$ output projection is zero-initialized, and its output is added to the original patch features. The native $32\times32$ grid is retained. The global aggregation block contains sixteen 64-dimensional cluster components and a 128-dimensional global component, giving 1152 dimensions. The local-feature projections are bias-free $768\rightarrow128$ maps applied after non-affine layer normalization. The content projections are bias-free $128\rightarrow32$ maps applied to the normalized local features. Both sets of projections use independent event and RGB parameters. RGB parameters are initialized by copying the event parameters and then optimized independently. Gradients propagate through both projections. The content block contains sixteen 32-dimensional components, with no further normalization after aggregation. Together, the trainable retrieval components contain 704851 parameters.

\subsection{Distance Consistency for Positive Weighting}
\label{sec:distance_chain}
The transition weights and distance-consistency weights are defined in Eqs.~\eqref{eq:distance_transition}--\eqref{eq:distance_weight} in the main text. The following rules specify how valid training chains are constructed.

We preserve the order of sampled observations within each acquisition stream. Each observation has an index in that sampled sequence, assigned before selecting the training regions. For a given event/RGB acquisition pair, neighboring queries must have consecutive sequence indices and belong to the same continuous acquisition segment. Thus, an observation omitted from that training pair breaks the chain rather than joining the observations on either side.

Acquisition segments separate non-increasing timestamps and long time gaps. To distinguish a gap from the usual sampling interval, let $\Delta t_{\mathrm{med}}$ be the median positive time interval between consecutive sampled observations in the stream. A time interval greater than $\max(2\,\mathrm{s},3\Delta t_{\mathrm{med}})$ starts a new segment. The threshold is 2\,s if $\Delta t_{\mathrm{med}}$ is unavailable. The initial window contains the current query and at most two queries on either side within its segment. We test possible RGB assignments using Eq.~\eqref{eq:distance_transition}. If necessary, we retain the longest contiguous subchain containing the current query that admits a nonzero-weight path. When no such subchain contains a neighbor, the final weights are $w_{qp}=1/|P_q|$, as in Eq.~\eqref{eq:positive_weights}.

\subsection{Training Sets and Averaging}
Local training selects the highest global scores separately within the valid positive and negative sets, retaining at most four and sixteen references, respectively. Smaller sets retain all available references. Only queries with valid positive and negative sets contribute to these objectives.

A training acquisition pair consists of one event query sequence and one RGB reference sequence. We compute the mean query loss separately for each acquisition pair, then take the arithmetic mean of those pair means. If there are $N_{\mathrm{pair}}$ acquisition pairs and pair $c$ contains $n_c$ query entries, the balanced training mean of a per-query loss $L_q$ is
\begin{equation}
\frac{1}{N_{\mathrm{pair}}}\sum_{c=1}^{N_{\mathrm{pair}}}\frac{1}{n_c}\sum_{q\in c}L_q.
\label{eq:cell_average}
\end{equation}
To implement this mean with batches sampled uniformly from the full training set, let $n_{\mathrm{tr}}=\sum_c n_c$ be the total number of entries. Each entry from acquisition pair $c$ receives a factor $n_{\mathrm{tr}}/(N_{\mathrm{pair}} n_c)$ before batch averaging, giving acquisition pairs equal expected contribution regardless of their query counts. Positive weights are recomputed from training scores before each epoch after the first and are treated as fixed targets throughout that epoch.

\subsection{Reranker Inputs and Architecture}
The frozen pairwise matcher produces a cosine similarity matrix over its sampled descriptors. From positive-similarity mutual nearest neighbors, we retain at most two matches with the highest cosine similarity in each of an $8\times8$ partition of the event image, giving at most 128 records. The eight entries of a record are
\begin{equation}
[x_E,y_E,x_R,y_R,c_{\mathrm{match}},
c_{\mathrm{match}}-c_E^{(2)},
c_{\mathrm{match}}-c_R^{(2)},c_{\mathrm{feat}}],
\label{eq:match_record}
\end{equation}
where $(x_E,y_E)$ and $(x_R,y_R)$ are the event and RGB endpoints, normalized by the corresponding image extent minus one, and $c_{\mathrm{match}}$ is their frozen matcher cosine similarity. Here $c_E^{(2)}$ is the second-highest similarity over RGB alternatives for the event endpoint, and $c_R^{(2)}$ is the corresponding value over event alternatives for the RGB endpoint. Both are computed over the sampled descriptor similarity matrix before selecting at most two correspondences per region of the $8\times8$ event-image partition. To compute $c_{\mathrm{feat}}$, we take the native 768-dimensional patch features containing the two endpoints, apply reranker-specific shared trainable layer normalization followed by independent modality-specific $768\rightarrow128$ linear projections with biases, and take their cosine similarity. For the $448\times448$ inputs and patch size 14, the patch column for normalized coordinate $x$ is $\lfloor\operatorname{round}(447x)/14\rfloor$, with the row obtained analogously.

The first seven entries are cached matching measurements. $c_{\mathrm{feat}}$ is computed from the current endpoint projections during the forward pass and appended to form the eight-dimensional input. The record embedding is an $8\rightarrow64$ linear projection. Each of the two Transformer encoder layers has four attention heads, a feed-forward width of 128, and zero dropout. Attention and mean pooling exclude padded records. The correction head has dimensions $65\rightarrow32\rightarrow1$ with a GELU activation between its linear layers. Its final layer is zero-initialized. A pair with no valid matches receives zero correction.

Training candidates are generated once from the frozen retrieval model. We keep its top thirty references and add up to four previously absent positives in the original gallery order. All positives already retrieved are retained. Geographic exclusion-band references are omitted from the loss. The endpoint projections and layer normalization, record embedding, Transformer, and correction head are trained with place-level labels. At inference, only the actual retrieved candidates are reranked.

The simple scoring controls in Table~\ref{tab:rerank_scoring} rank candidates by match count, sum or mean of retained matcher cosine similarities. All use stable descending sorting, with ties preserving the first-stage retrieval order.

\section{Supplementary Experimental Results}
\label{sec:supplement}
The following sections specify the evaluation protocol, extend the recall comparisons, examine query and map acquisition conditions, and analyze computational cost and descriptor settings. Recall is reported as a percentage.

\subsection{Protocol and Reproduction}
\label{sec:supp_protocol}
Table~\ref{tab:protocol} lists the event observations and RGB references in each split. All test queries search the dataset's daytime RGB map. Brisbane contains 5165 indexed training event observations, of which 5142 have a reference within 10\,m and contribute to training. The remaining 23 observations are retained in the index but excluded from supervision. Sampling targets 5\,m spacing and also retains segment endpoints and observations needed for reference coverage.

For ViViD++, test queries occupy a designated geographic region. The RGB map extends 10\,m beyond its boundaries to cover queries near the edges. Training observations are separated from the positions used to construct the test split by a 35\,m buffer. On NSAVP Route 0 (R0), three held-out test segments total 2.027\,km along a 6.757\,km route. The reference map covers these segments, and a 35\,m buffer separates training observations from the test regions. All test queries in Table~\ref{tab:protocol} have at least one geographically positive reference.

Geographic labels use GNSS-based positions. Brisbane uses horizontal great-circle distance computed with the haversine formula. NSAVP uses Euclidean distance between the camera housing centers in Earth-centered coordinates. For ViViD++, let $d$ be horizontal great-circle distance and $\epsilon$ the protocol's allowance for localization and timing uncertainty. A reference is positive when $d+\epsilon\leq10\,\mathrm m$. Among the remaining references, those with $d-\epsilon\leq35\,\mathrm m$ are excluded from training negatives. These references remain in the test map, where a retrieval is counted as correct only if it satisfies the positive criterion.

\begin{table}[H]
\centering
\small
\setlength{\tabcolsep}{5pt}
\caption{Dataset sizes and daytime RGB maps. Train Event counts indexed observations. Brisbane uses 5142 of its 5165 indexed observations for supervision. NSAVP Route 1 (R1) is evaluated using models trained on Route 0 (R0).}
\label{tab:protocol}
\begin{tabular}{lrrrrl}
\toprule
Dataset & Train Event & Train RGB & Test queries & Test RGB & RGB map \\
\midrule
Brisbane & 5165 & 1046 & 1738 & 352 & Daytime \\
ViViD++ & 2193 & 2193 & 681 & 218 & Day1 \\
NSAVP R0 & 2505 & 1909 & 1135 & 871 & Afternoon \\
NSAVP R1 & -- & -- & 1015 & 3831 & Afternoon \\
\bottomrule
\end{tabular}
\end{table}

NSAVP Route 1 (R1) evaluates transfer to another route using the retrieval models and rerankers trained on Route 0 (R0). Its 1015 event queries search 3831 afternoon RGB references. An additional 451 observations have no reference within 10\,m and are excluded from this evaluation. No R1 observations are used for training or model selection.

Our retrieval model and the learned aggregation controls are trained for ten epochs, totaling 1610, 2060, and 790 updates on Brisbane, ViViD++, and NSAVP, respectively. Their encoders remain frozen. Retrieval and reranking checkpoints are selected by R@1 over all test queries against the corresponding daytime RGB map, retaining the earlier checkpoint on ties. The compared published methods use their previously selected checkpoints. The NSAVP R1 evaluation uses the selected R0 checkpoints without further selection.

\paragraph{Image-based baselines and adaptation.}
SALAD~\cite{izquierdo2024salad} and BoQ~\cite{alibey2024boq} use their official DINOv2-based models, and MegaLoc~\cite{berton2025megaloc} uses its official model. Their descriptors have 8448, 12288, and 8448 dimensions, respectively. Inputs are $322\times322$, with each model's resizing and normalization procedure. For an event descriptor $e$, linear adaptation produces $\operatorname{normalize}(e+We)$, where $W$ is a same-dimensional, bias-free, zero-initialized matrix. Only $W$ is trained using the training split's place labels.

For the E2VID variants, each query's preceding 100\,ms of events is divided into four 25\,ms segments, each encoded as a five-channel voxel grid with temporal interpolation and normalization. The official pretrained recurrent U-Net processes these segments sequentially, with ConvLSTM state reset at the start of every query. We use the fourth output, remove padding, apply light sharpening, and convert it to an 8-bit grayscale image at the native camera resolution. Replicating grayscale into three channels gives the input to each RGB retriever's standard preprocessing. The same residual linear mapping is trained with the existing TRAIN place labels, retrieval loss, and optimizer settings; the pretrained retriever and RGB map descriptors remain unchanged.

Pair-VPR~\cite{hausler2025pair}, SelaVPR++~\cite{lu2026selaplus}, and FoL~\cite{wang2025fol} use official ViT-B/14 models. Pair-VPR has a twelve-layer pair decoder and a 512-dimensional global descriptor. SelaVPR++ uses GeM with a 512-bit retrieval code and a 2048-dimensional floating-point descriptor. FoL produces 8448-dimensional global and 128-dimensional local descriptors. Their event inputs are three-channel polarity log-count images from 100\,ms windows, resized without cropping to $322\times322$ for Pair-VPR and SelaVPR++, and $504\times504$ for FoL.

Pair-VPR first learns an event-side residual linear mapping of its global descriptor, then fine-tunes only the original pair-scoring MLP, keeping the encoder, pair decoder, and original descriptor head frozen. SelaVPR++ jointly learns event-side residual linear mappings of its 512-dimensional pre-binarization features and 2048-dimensional floating-point descriptors, using a straight-through estimator for binarization. FoL first learns its event-side global residual linear mapping, fixes it, and then learns a local residual linear mapping. The RGB branches and remaining pretrained components stay frozen. Rows marked frozen evaluate the official pretrained models on the same event representations and RGB maps, without learning the event-side adaptation or fine-tuning the scoring MLP.

Pair-VPR, SelaVPR++, and FoL each rerank their own thirty retrieved references. Pair-VPR sums the original pair scores for both input orders. SelaVPR++ reranks Hamming-retrieved candidates by floating-point descriptor $L_2$ distance. FoL ranks by the number of mutual nearest-neighbor local matches with cosine similarity above 0.7. All use the same queries, galleries, geographic positives, and training exclusion rules. Exclusion-band references retain their rank positions at test time. On NSAVP Route 1, adapted baselines use the weights learned on Route 0. Frozen variants use official pretrained weights.

\paragraph{Independent reimplementation of Ji et al.}
Our reimplementation of Ji et al.~\cite{ji2023crossmodal} uses two VGG16 branches, convolutional retrieval heads, and separate 64-cluster NetVLAD modules, producing 32768-dimensional descriptors. Events are represented by a 100\,ms occupancy distance map replicated over three channels. Both branches are trained for 8000 updates with triplet and classification losses, retaining the compact bilinear pooling and multilayer-perceptron auxiliary classification path. The distance-map preprocessing is an independent approximation of the original denoising and completion procedure. Evaluation uses the same geographic splits and criteria for a retrieval hit and retrieves with the descriptors alone. The original hybrid classification reranking is omitted.

\subsection{Retrieval and New-Route Results}
\label{sec:supp_full}
REALM mean averages frozen REALM features to 768 dimensions. Table~\ref{tab:supp_full} extends the main comparisons to R@10 and R@30, showing whether a correct place is retrieved beyond the top-ranked reference. It includes official pretrained models without event-side adaptation, the adapted image-based methods, and the Matched SALAD and Independent K/V aggregation controls defined in Section~\ref{sec:experiments}. Brisbane, ViViD++, and NSAVP Route 0 use their daytime RGB maps. The NSAVP Route 1 results use models trained and selected on Route 0, extending the new-route comparison in Table~\ref{tab:transfer}.

\begingroup
\small
\setlength{\tabcolsep}{4.5pt}
\begin{longtable}{llrrrrr}
\caption{Retrieval and new-route results. Recall is computed over all queries. $D$ is the global descriptor dimension. SelaVPR++ uses a 512-bit retrieval code. Frozen denotes official pretrained weights without event-side adaptation. $^{\ast}$ denotes event-side descriptor adaptation. $^{\dagger}$ denotes event-side global descriptor adaptation and fine-tuning of the original pair-scoring MLP. Reranking methods reorder their own top 30 references. Bold and underline mark the best and second-best results within each dataset and stage, respectively.}\label{tab:supp_full}\\
\toprule
Dataset & Method & $D$ & R@1 & R@5 & R@10 & R@30 \\
\midrule
\endfirsthead
\caption[]{Retrieval and new-route results (continued).}\\
\toprule
Dataset & Method & $D$ & R@1 & R@5 & R@10 & R@30 \\
\midrule
\endhead
\bottomrule
\endfoot
\multicolumn{7}{l}{Brisbane -- Retrieval + rerank} \\*
Brisbane & Pair-VPR (frozen) & 512 & 2.36 & 6.79 & 11.51 & 23.59 \\
Brisbane & SelaVPR++ (frozen) & 512\,bits & 8.92 & 20.71 & 29.23 & 44.59 \\
Brisbane & FoL (frozen) & 8448 & 9.49 & 21.98 & 31.07 & 44.76 \\
Brisbane & Pair-VPR\(^{\dagger}\) & 512 & 3.80 & 15.48 & 25.83 & 47.87 \\
Brisbane & SelaVPR++\(^{\ast}\) & 512\,bits & 10.47 & 25.55 & 35.10 & 50.92 \\
Brisbane & FoL\(^{\ast}\) & 8448 & 9.15 & 25.37 & 37.97 & 54.95 \\
Brisbane & Independent K/V + rerank & 1664 & \textbf{24.86} & \underline{37.86} & \underline{45.40} & \underline{59.84} \\
Brisbane & Ours + rerank & 1664 & \underline{24.11} & \textbf{40.10} & \textbf{47.47} & \textbf{62.66} \\
\midrule
\multicolumn{7}{l}{Brisbane -- Retrieval} \\*
Brisbane & SALAD (frozen) & 8448 & 7.02 & 19.51 & 28.77 & 46.95 \\
Brisbane & MegaLoc (frozen) & 8448 & 6.39 & 15.88 & 22.90 & 40.33 \\
Brisbane & BoQ (frozen) & 12288 & 7.77 & 21.81 & 29.80 & 47.18 \\
Brisbane & REALM mean & 768 & 1.78 & 6.39 & 10.87 & 25.14 \\
Brisbane & SALAD\(^{\ast}\) & 8448 & 10.07 & 24.74 & 35.62 & 56.39 \\
Brisbane & MegaLoc\(^{\ast}\) & 8448 & 8.40 & 21.23 & 31.01 & 51.27 \\
Brisbane & BoQ\(^{\ast}\) & 12288 & 10.24 & 24.97 & 34.93 & 54.49 \\
Brisbane & Ji et al.~\cite{ji2023crossmodal} & 32768 & 3.91 & 10.70 & 16.40 & 34.81 \\
Brisbane & Matched SALAD & 1664 & 13.58 & \underline{32.45} & \underline{43.44} & \underline{60.18} \\
Brisbane & Independent K/V & 1664 & \underline{14.56} & 32.11 & 42.00 & 59.84 \\
Brisbane & Ours & 1664 & \textbf{14.90} & \textbf{33.66} & \textbf{44.36} & \textbf{62.66} \\
\midrule
\multicolumn{7}{l}{ViViD++ -- Retrieval + rerank} \\*
ViViD++ & Pair-VPR (frozen) & 512 & 26.73 & 60.94 & 73.13 & 85.32 \\
ViViD++ & SelaVPR++ (frozen) & 512\,bits & 13.80 & 47.87 & 67.84 & 90.46 \\
ViViD++ & FoL (frozen) & 8448 & 26.73 & 63.88 & 81.06 & 93.10 \\
ViViD++ & Pair-VPR\(^{\dagger}\) & 512 & 50.66 & 82.23 & 87.96 & 93.10 \\
ViViD++ & SelaVPR++\(^{\ast}\) & 512\,bits & 35.83 & 71.66 & 81.50 & 92.95 \\
ViViD++ & FoL\(^{\ast}\) & 8448 & 33.77 & 79.15 & \underline{90.46} & \textbf{97.80} \\
ViViD++ & Independent K/V + rerank & 1664 & \underline{80.32} & \underline{88.84} & 89.87 & 94.86 \\
ViViD++ & Ours + rerank & 1664 & \textbf{82.67} & \textbf{89.72} & \textbf{91.92} & \underline{95.01} \\
\midrule
\multicolumn{7}{l}{ViViD++ -- Retrieval} \\*
ViViD++ & SALAD (frozen) & 8448 & 24.23 & 65.49 & 81.06 & \underline{95.30} \\
ViViD++ & MegaLoc (frozen) & 8448 & 24.38 & 52.57 & 69.31 & 87.22 \\
ViViD++ & BoQ (frozen) & 12288 & 30.10 & 70.63 & 85.76 & \textbf{95.59} \\
ViViD++ & REALM mean & 768 & 0.73 & 12.33 & 28.93 & 59.18 \\
ViViD++ & SALAD\(^{\ast}\) & 8448 & 46.11 & 77.97 & \underline{86.93} & 93.54 \\
ViViD++ & MegaLoc\(^{\ast}\) & 8448 & 30.98 & 65.79 & 77.39 & 92.22 \\
ViViD++ & BoQ\(^{\ast}\) & 12288 & 40.09 & 77.83 & 86.05 & 95.15 \\
ViViD++ & Ji et al.~\cite{ji2023crossmodal} & 32768 & 1.47 & 14.10 & 26.73 & 38.62 \\
ViViD++ & Matched SALAD & 1664 & 53.60 & 79.30 & 86.05 & 93.39 \\
ViViD++ & Independent K/V & 1664 & \underline{57.56} & \underline{81.06} & 84.29 & 94.86 \\
ViViD++ & Ours & 1664 & \textbf{60.06} & \textbf{84.58} & \textbf{88.69} & 95.01 \\
\midrule
\multicolumn{7}{l}{NSAVP R0 -- Retrieval + rerank} \\*
NSAVP R0 & Pair-VPR (frozen) & 512 & 53.57 & 57.97 & 59.91 & 64.41 \\
NSAVP R0 & SelaVPR++ (frozen) & 512\,bits & 66.78 & 76.65 & 78.94 & 82.20 \\
NSAVP R0 & FoL (frozen) & 8448 & 65.20 & 77.18 & 80.88 & 84.05 \\
NSAVP R0 & Pair-VPR\(^{\dagger}\) & 512 & 68.81 & 77.71 & 81.50 & 83.70 \\
NSAVP R0 & SelaVPR++\(^{\ast}\) & 512\,bits & 72.33 & 82.64 & 85.55 & 88.37 \\
NSAVP R0 & FoL\(^{\ast}\) & 8448 & 70.22 & 83.52 & 87.22 & 90.04 \\
NSAVP R0 & Independent K/V + rerank & 1664 & \underline{87.49} & \underline{90.40} & \underline{91.10} & \underline{91.81} \\
NSAVP R0 & Ours + rerank & 1664 & \textbf{89.34} & \textbf{91.98} & \textbf{92.60} & \textbf{93.57} \\
\midrule
\multicolumn{7}{l}{NSAVP R0 -- Retrieval} \\*
NSAVP R0 & SALAD (frozen) & 8448 & 56.56 & 69.69 & 74.01 & 81.50 \\
NSAVP R0 & MegaLoc (frozen) & 8448 & 52.42 & 67.67 & 72.33 & 79.65 \\
NSAVP R0 & BoQ (frozen) & 12288 & 67.22 & 79.65 & 83.88 & 90.31 \\
NSAVP R0 & REALM mean & 768 & 13.57 & 21.76 & 27.67 & 39.74 \\
NSAVP R0 & SALAD\(^{\ast}\) & 8448 & 68.63 & \underline{81.94} & 85.99 & \underline{93.13} \\
NSAVP R0 & MegaLoc\(^{\ast}\) & 8448 & 57.53 & 74.54 & 79.38 & 86.78 \\
NSAVP R0 & BoQ\(^{\ast}\) & 12288 & \textbf{71.98} & \textbf{84.41} & \textbf{87.67} & 92.78 \\
NSAVP R0 & Ji et al.~\cite{ji2023crossmodal} & 32768 & 0.97 & 3.35 & 4.93 & 9.25 \\
NSAVP R0 & Matched SALAD & 1664 & 64.05 & 76.48 & 81.41 & 88.90 \\
NSAVP R0 & Independent K/V & 1664 & 68.11 & 80.53 & 85.11 & 91.81 \\
NSAVP R0 & Ours & 1664 & \underline{71.37} & 81.41 & \underline{87.49} & \textbf{93.57} \\
\midrule
\multicolumn{7}{l}{NSAVP R1 -- Retrieval + rerank} \\*
NSAVP R1 & Pair-VPR (frozen) & 512 & 67.19 & 71.23 & 71.82 & 73.20 \\
NSAVP R1 & SelaVPR++ (frozen) & 512\,bits & 80.69 & 87.49 & 88.28 & 88.97 \\
NSAVP R1 & FoL (frozen) & 8448 & 78.62 & 87.98 & 89.85 & 90.94 \\
NSAVP R1 & Pair-VPR\(^{\dagger}\) & 512 & 84.93 & 89.46 & 90.34 & 90.64 \\
NSAVP R1 & SelaVPR++\(^{\ast}\) & 512\,bits & 89.75 & \underline{95.37} & 95.76 & 96.06 \\
NSAVP R1 & FoL\(^{\ast}\) & 8448 & 86.60 & 94.19 & 95.17 & 95.96 \\
NSAVP R1 & Independent K/V + rerank & 1664 & \underline{96.95} & \textbf{97.73} & \textbf{97.93} & \textbf{97.93} \\
NSAVP R1 & Ours + rerank & 1664 & \textbf{97.34} & \textbf{97.73} & \underline{97.83} & \underline{97.83} \\
\midrule
\multicolumn{7}{l}{NSAVP R1 -- Retrieval} \\*
NSAVP R1 & BoQ (frozen) & 12288 & 85.91 & 93.99 & 95.57 & 97.64 \\
NSAVP R1 & REALM mean & 768 & 15.67 & 29.16 & 37.93 & 57.24 \\
NSAVP R1 & SALAD\(^{\ast}\) & 8448 & 84.43 & 94.29 & 96.45 & 97.04 \\
NSAVP R1 & MegaLoc\(^{\ast}\) & 8448 & 74.68 & 89.56 & 93.20 & 95.96 \\
NSAVP R1 & BoQ\(^{\ast}\) & 12288 & \textbf{88.77} & \textbf{96.06} & \textbf{97.24} & \textbf{98.42} \\
NSAVP R1 & Ji et al.~\cite{ji2023crossmodal} & 32768 & 0.39 & 0.89 & 1.48 & 2.86 \\
NSAVP R1 & Matched SALAD & 1664 & 83.74 & 92.71 & 95.37 & 97.44 \\
NSAVP R1 & Independent K/V & 1664 & 85.62 & 94.19 & 95.17 & \underline{97.93} \\
NSAVP R1 & Ours & 1664 & \underline{88.47} & \underline{94.98} & \underline{96.95} & 97.83 \\
\end{longtable}
\endgroup

\subsection{Query and Map Acquisition Conditions}
\label{sec:supp_conditions}
We examine changes in the query observation and in the RGB map separately. Table~\ref{tab:supp_conditions}(a) keeps the daytime map fixed and reports R@1 and R@5 for each of the twelve query conditions, extending Table~\ref{tab:conditions}. Panels (b,c) instead vary the map acquisition condition in ViViD++: queries from Day1, Day2, Evening, or Night search each of the other three RGB maps, giving twelve directed query--map pairs. Models in this comparison are selected by recall averaged over the acquisition pairs.

\begin{table}[H]
\centering
\small
\setlength{\tabcolsep}{5pt}
\caption{Query and map acquisition conditions. (a) Query conditions against the fixed daytime maps. $^{\ast}$ denotes event-side descriptor adaptation. $^{\dagger}$ denotes event-side global descriptor adaptation and fine-tuning of the original pair-scoring MLP. Pair-VPR, SelaVPR++, FoL, and Ours + rerank use top-30 reranking. Bold and underline mark the best and second-best results for each query condition and metric across both panels.}
\label{tab:supp_conditions}
\begin{tabular}{llrrrrrrr}
	\toprule
& & & \multicolumn{2}{c}{Pair-VPR$^{\dagger}$} & \multicolumn{2}{c}{SelaVPR++$^{\ast}$} & \multicolumn{2}{c}{FoL$^{\ast}$} \\
	Dataset & Query & Count & R@1 & R@5 & R@1 & R@5 & R@1 & R@5 \\
\midrule
Brisbane & Day & 348 & 8.62 & 29.02 & 27.59 & 56.32 & 22.70 & 53.45 \\
Brisbane & Morning & 341 & 2.35 & 12.90 & 9.97 & 26.98 & 6.45 & 22.58 \\
Brisbane & Sunrise & 352 & 3.98 & 12.50 & 6.53 & 19.03 & 4.26 & 19.32 \\
Brisbane & Sunset & 340 & 2.06 & 10.88 & 3.82 & 15.88 & \textbf{7.06} & \textbf{18.53} \\
Brisbane & Night & 357 & 1.96 & \underline{12.04} & \underline{4.48} & 9.80 & \textbf{5.32} & \textbf{13.17} \\
ViViD++ & Day1 & 180 & 61.11 & \textbf{95.00} & 38.89 & 72.78 & 39.44 & 86.11 \\
ViViD++ & Day2 & 171 & 52.63 & 82.46 & 35.09 & 73.68 & 36.26 & 83.63 \\
ViViD++ & Evening & 160 & 44.38 & 79.38 & 26.88 & 69.38 & 25.62 & 72.50 \\
ViViD++ & Night & 170 & 43.53 & 71.18 & 41.76 & 70.59 & 32.94 & 73.53 \\
NSAVP R0 & Afternoon & 374 & 93.32 & 96.79 & 94.65 & 98.66 & 89.84 & 98.40 \\
NSAVP R0 & Sunset & 382 & 86.65 & 92.93 & 89.79 & \underline{98.43} & 86.13 & 96.07 \\
NSAVP R0 & Night & 379 & 26.65 & 43.54 & 32.72 & 50.92 & \underline{34.83} & \underline{56.20} \\
\bottomrule
\end{tabular}
\end{table}

\begin{table}[H]
\centering
\small
\setlength{\tabcolsep}{5pt}
\ContinuedFloat
\caption{Query and map acquisition conditions. (a) Continued. The same query conditions and metrics as in the preceding panel. Bold and underline mark the best and second-best results across the six methods.}
\begin{tabular}{llrrrrrrr}
\toprule
& & & \multicolumn{2}{c}{Ours + rerank} & \multicolumn{2}{c}{BoQ$^{\ast}$} & \multicolumn{2}{c}{Ours} \\
Dataset & Query & Count & R@1 & R@5 & R@1 & R@5 & R@1 & R@5 \\
\midrule
Brisbane & Day & 348 & \textbf{70.98} & \textbf{90.52} & 27.01 & 54.31 & \underline{38.79} & \underline{75.57} \\
Brisbane & Morning & 341 & \textbf{29.33} & \textbf{53.67} & 9.97 & 23.46 & \underline{16.42} & \underline{42.82} \\
Brisbane & Sunrise & 352 & \textbf{12.22} & \textbf{32.10} & 5.11 & 18.75 & \underline{9.66} & \underline{25.85} \\
Brisbane & Sunset & 340 & 3.82 & 12.65 & 5.29 & \underline{18.24} & \underline{5.88} & 13.53 \\
Brisbane & Night & 357 & \underline{4.48} & \underline{12.04} & 3.92 & 10.36 & 3.92 & 10.92 \\
ViViD++ & Day1 & 180 & \textbf{91.67} & \underline{92.78} & 46.67 & 83.33 & \underline{70.00} & 89.44 \\
ViViD++ & Day2 & 171 & \textbf{90.06} & \textbf{91.23} & 39.18 & 77.78 & \underline{60.82} & \underline{84.21} \\
ViViD++ & Evening & 160 & \textbf{80.63} & \textbf{88.13} & 31.87 & 74.38 & \underline{61.25} & \underline{80.63} \\
ViViD++ & Night & 170 & \textbf{67.65} & \textbf{86.47} & 41.76 & 75.29 & \underline{47.65} & \underline{83.53} \\
NSAVP R0 & Afternoon & 374 & \textbf{100.00} & \textbf{100.00} & 94.39 & \underline{99.73} & \underline{95.72} & 99.20 \\
NSAVP R0 & Sunset & 382 & \textbf{99.21} & \textbf{99.74} & \underline{90.05} & 97.38 & 86.39 & 95.81 \\
NSAVP R0 & Night & 379 & \textbf{68.87} & \textbf{76.25} & 31.66 & \underline{56.20} & 32.19 & 49.34 \\
\bottomrule
\end{tabular}
\end{table}

\begin{table}[H]
\centering
\small
\setlength{\tabcolsep}{5pt}
\ContinuedFloat
\caption{Query and map acquisition conditions. (b) ViViD++ with different query and RGB-map acquisition conditions. Each entry gives R@1 / R@5. Arrows run from the query condition to the map condition. $^{\ast}$ denotes event-side descriptor adaptation. Bold and underline mark the best and second-best results for each metric in each row.}
\begin{tabular}{lrrrrr}
\toprule
Query / gallery & SALAD$^{\ast}$ & MegaLoc$^{\ast}$ & BoQ$^{\ast}$ & Independent K/V & Ours \\
\midrule
Day1 $\to$ Day2 & \underline{53.33} / 77.78 & 34.44 / 73.89 & 31.67 / 72.22 & \underline{53.33} / \textbf{83.33} & \textbf{58.33} / \underline{82.78} \\
Day1 $\to$ Evening & 47.78 / \textbf{80.00} & 26.67 / 58.33 & 38.33 / \underline{75.56} & \textbf{52.78} / 73.89 & \underline{52.22} / 73.33 \\
Day1 $\to$ Night & 36.11 / 61.67 & 32.22 / 54.44 & 30.56 / 55.56 & \underline{48.89} / \underline{70.00} & \textbf{52.78} / \textbf{75.00} \\
Day2 $\to$ Day1 & 50.88 / 79.53 & 38.01 / 71.34 & 39.18 / 77.78 & \underline{60.23} / \underline{80.70} & \textbf{60.82} / \textbf{84.21} \\
Day2 $\to$ Evening & 47.95 / \textbf{74.85} & 32.75 / 61.40 & 34.50 / 71.93 & \textbf{52.05} / \underline{72.51} & \underline{49.71} / \textbf{74.85} \\
Day2 $\to$ Night & 32.75 / 64.91 & 23.98 / 58.48 & 28.66 / 59.65 & \textbf{53.80} / \underline{71.93} & \underline{53.22} / \textbf{77.19} \\
Evening $\to$ Day1 & 45.00 / 80.00 & 30.00 / 65.00 & 31.88 / 74.38 & \underline{52.50} / \textbf{81.88} & \textbf{61.25} / \underline{80.63} \\
Evening $\to$ Day2 & 46.88 / 78.75 & 30.00 / 70.63 & 28.13 / 74.38 & \underline{53.13} / \underline{85.63} & \textbf{56.88} / \textbf{86.25} \\
Evening $\to$ Night & 28.75 / 60.63 & 24.38 / 58.13 & 32.50 / \underline{69.38} & \textbf{45.63} / 68.75 & \underline{43.75} / \textbf{70.00} \\
Night $\to$ Day1 & 33.53 / 65.88 & 21.18 / 58.24 & 41.76 / \underline{75.29} & \underline{47.06} / \textbf{83.53} & \textbf{47.65} / \textbf{83.53} \\
Night $\to$ Day2 & 34.71 / 69.41 & 20.59 / 48.82 & 32.35 / 65.29 & \textbf{49.41} / \underline{75.88} & \underline{46.47} / \textbf{80.00} \\
Night $\to$ Evening & 34.71 / 65.29 & 21.76 / 54.12 & 32.94 / 67.06 & \underline{48.82} / \underline{75.88} & \textbf{55.29} / \textbf{81.18} \\
\bottomrule
\end{tabular}
\end{table}

\begin{table}[H]
\centering
\small
\setlength{\tabcolsep}{5pt}
\ContinuedFloat
\caption{Query and map acquisition conditions. (c) The same cross-gallery comparison as (b), reporting R@10 / R@30. $^{\ast}$ denotes event-side descriptor adaptation. Bold and underline mark the best and second-best results for each metric in each row.}
\begin{tabular}{lrrrrr}
\toprule
Query / gallery & SALAD$^{\ast}$ & MegaLoc$^{\ast}$ & BoQ$^{\ast}$ & Independent K/V & Ours \\
\midrule
Day1 $\to$ Day2 & 82.22 / 94.44 & 87.22 / \textbf{97.78} & 87.22 / 96.67 & \underline{87.78} / \underline{97.22} & \textbf{88.89} / 94.44 \\
Day1 $\to$ Evening & \underline{83.89} / 91.67 & 71.67 / 91.67 & 83.33 / \underline{95.00} & \textbf{86.11} / \textbf{97.22} & \underline{83.89} / 92.22 \\
Day1 $\to$ Night & 76.67 / 90.56 & 66.11 / 90.56 & \underline{77.22} / \textbf{95.00} & 75.00 / \underline{94.44} & \textbf{80.56} / 93.33 \\
Day2 $\to$ Day1 & \textbf{89.47} / 92.98 & 79.53 / 91.81 & 86.55 / \underline{95.32} & \underline{87.13} / \textbf{97.08} & 86.55 / 94.74 \\
Day2 $\to$ Evening & \underline{84.21} / \underline{95.91} & 78.95 / 93.57 & 81.87 / 90.06 & 81.87 / \textbf{97.08} & \textbf{88.89} / \underline{95.91} \\
Day2 $\to$ Night & \underline{81.87} / 95.32 & 73.10 / 94.15 & 80.12 / 96.49 & 80.70 / \textbf{98.25} & \textbf{86.55} / \underline{97.66} \\
Evening $\to$ Day1 & \underline{85.63} / 91.25 & 74.38 / 90.63 & 83.75 / \underline{93.13} & \textbf{86.25} / \textbf{94.38} & 80.63 / 90.63 \\
Evening $\to$ Day2 & 85.00 / 92.50 & 83.75 / 93.75 & 85.63 / 95.00 & \underline{93.13} / \textbf{100.00} & \textbf{94.38} / \underline{97.50} \\
Evening $\to$ Night & \underline{81.25} / 90.00 & 73.75 / 91.88 & \textbf{85.00} / 91.25 & 74.38 / \textbf{96.88} & \underline{81.25} / \underline{93.75} \\
Night $\to$ Day1 & 81.18 / 94.71 & 72.35 / 88.82 & 84.71 / 94.71 & \underline{91.76} / \textbf{99.41} & \textbf{94.71} / \underline{98.82} \\
Night $\to$ Day2 & 80.00 / 97.06 & 68.82 / 88.82 & 79.41 / 94.71 & \underline{86.47} / \underline{98.82} & \textbf{90.59} / \textbf{100.00} \\
Night $\to$ Evening & 78.82 / \textbf{97.06} & 69.41 / 90.00 & 74.12 / 89.41 & \underline{82.94} / 95.29 & \textbf{88.24} / \underline{96.47} \\
\bottomrule
\end{tabular}
\end{table}

Table~\ref{tab:supp_e2vid} reports E2VID reconstruction-based retrieval by query condition, with and without event-side linear adaptation. All conditions use the same fixed daytime maps as Table~\ref{tab:main}.

\begin{table}[H]
\centering
\small
\setlength{\tabcolsep}{6pt}
\caption{E2VID-based retrieval R@1 (\%) by query condition. Frozen uses the pretrained RGB retriever directly; $+\mathrm{linear}$ uses the same event-side residual descriptor adaptation as Table~\ref{tab:main}. Bold marks the highest result in each row across the six configurations.}
\label{tab:supp_e2vid}
\begin{tabular}{llrrrrrr}
\toprule
& & \multicolumn{2}{c}{SALAD} & \multicolumn{2}{c}{MegaLoc} & \multicolumn{2}{c}{BoQ} \\
Dataset & Query & Frozen & $+\mathrm{linear}$ & Frozen & $+\mathrm{linear}$ & Frozen & $+\mathrm{linear}$ \\
\midrule
Brisbane & Day & 7.18 & \textbf{12.36} & 5.46 & 10.34 & 10.06 & \textbf{12.36} \\
 & Morning & 1.17 & \textbf{7.92} & 0.59 & 6.45 & 2.64 & 4.99 \\
 & Sunrise & 3.12 & \textbf{5.68} & 1.42 & \textbf{5.68} & 2.84 & 5.11 \\
 & Sunset & 2.94 & \textbf{3.53} & 2.65 & 2.65 & 1.47 & 2.94 \\
 & Night & 2.24 & \textbf{4.20} & 0.84 & 2.24 & 0.84 & 2.80 \\
\midrule
ViViD++ & Day1 & 22.22 & \textbf{41.11} & 23.33 & 32.22 & 23.89 & 35.00 \\
 & Day2 & 19.30 & \textbf{35.09} & 23.98 & 30.99 & 15.20 & 23.39 \\
 & Evening & 10.00 & \textbf{27.50} & 13.75 & 23.75 & 9.38 & 16.88 \\
 & Night & 20.00 & 31.76 & 19.41 & 28.24 & 21.18 & \textbf{35.29} \\
\midrule
NSAVP R0 & Afternoon & 98.93 & \textbf{100.00} & 96.79 & 97.59 & \textbf{100.00} & \textbf{100.00} \\
 & Sunset & 84.03 & \textbf{90.84} & 83.51 & 86.13 & 87.43 & 90.31 \\
 & Night & 10.03 & 17.41 & 5.28 & 10.55 & 11.87 & \textbf{20.32} \\
\bottomrule
\end{tabular}
\end{table}

\subsection{Computational Cost and Descriptor Settings}

\label{sec:supp_design}
\begin{table}[H]
\centering
\small
\setlength{\tabcolsep}{3pt}
\caption{Cost and storage. (a) Median latency after warm-up, from prepared voxel to ranking. Latency/GPU pairs give complete system / retrieval. CPU voxel cost is shared. GPU is peak allocated memory. (b) FP32 global descriptors, native local RGB features, map-image Index and stored query--reference Pairs.}
\label{tab:cost}
\begin{tabular}{lrrr}
\toprule
\multicolumn{4}{l}{(a) Latency (ms) and GPU memory (GiB)} \\
Dataset & Latency & CPU voxel & GPU \\
\midrule
Brisbane & 200.89 / 16.11 & 17.15 & 2.53 / 0.83 \\
ViViD++ & 197.62 / 16.04 & 11.41 & 2.53 / 0.83 \\
NSAVP & 199.97 / 16.43 & 64.20 & 2.54 / 0.83 \\
\bottomrule
\end{tabular}

\smallskip
\setlength{\tabcolsep}{2.5pt}
\begin{tabular}{lrrrrr}
\toprule
\multicolumn{6}{l}{(b) Map payloads (MiB)} \\
Dataset & Global & Local & Index & Pairs & Total \\
\midrule
Brisbane & 2.23 & 1057.03 & 0.06 & 0.00 & 1059.32 \\
ViViD++ & 1.38 & 654.64 & 0.06 & 0.00 & 656.08 \\
NSAVP & 5.53 & 2615.55 & 0.07 & 0.00 & 2621.15 \\
\bottomrule
\end{tabular}
\end{table}

\paragraph{Timing and memory protocol.}
Table~\ref{tab:cost} reports median query latency after warm-up on an RTX 4090. Timing starts from a voxel grid in CPU memory and includes GPU transfer, event encoding, retrieval, and, for the complete system, local matching and reranking. CPU voxel construction is reported separately. Measurements use query batch size one, matching batch size four, four CPU threads, and FP32 computation with TF32 disabled. Peak GPU memory denotes allocated GPU memory during measurement. Map storage counts global descriptors, local RGB features, and metadata.

\paragraph{Number of reranked candidates.}
Figure~\ref{fig:supp_budget}(a--c) tests how candidate-level comparison changes recognition as more retrieved references are reranked. For Ours and Independent K/V, each retrieval model uses the reranker trained on its own candidates. We rerank the first $K\in\{5,10,20,30\}$ references and leave the remaining retrieval order unchanged. $K=0$ evaluates the descriptor without reranking. The curves use the models and fixed daytime maps from the main comparison, with recall computed over all queries.

\paragraph{Content descriptor dimension.}
Figure~\ref{fig:supp_budget}(d) examines the size of the independently encoded retrieval descriptor on NSAVP Route 0. With sixteen templates and an unchanged 1152-dimensional global block, using 16, 32, or 64 content dimensions per template gives total descriptor sizes of 1408, 1664, or 2176. We evaluate retrieval on the 1135 queries against the afternoon RGB map. The 32-dimensional setting achieves the highest R@1 among these three settings.

\setcounter{figure}{0}
\renewcommand{\thefigure}{S\arabic{figure}}
\renewcommand{\theHfigure}{supp.\arabic{figure}}
\begin{figure}[H]
\centering
\includegraphics[width=0.7\linewidth]{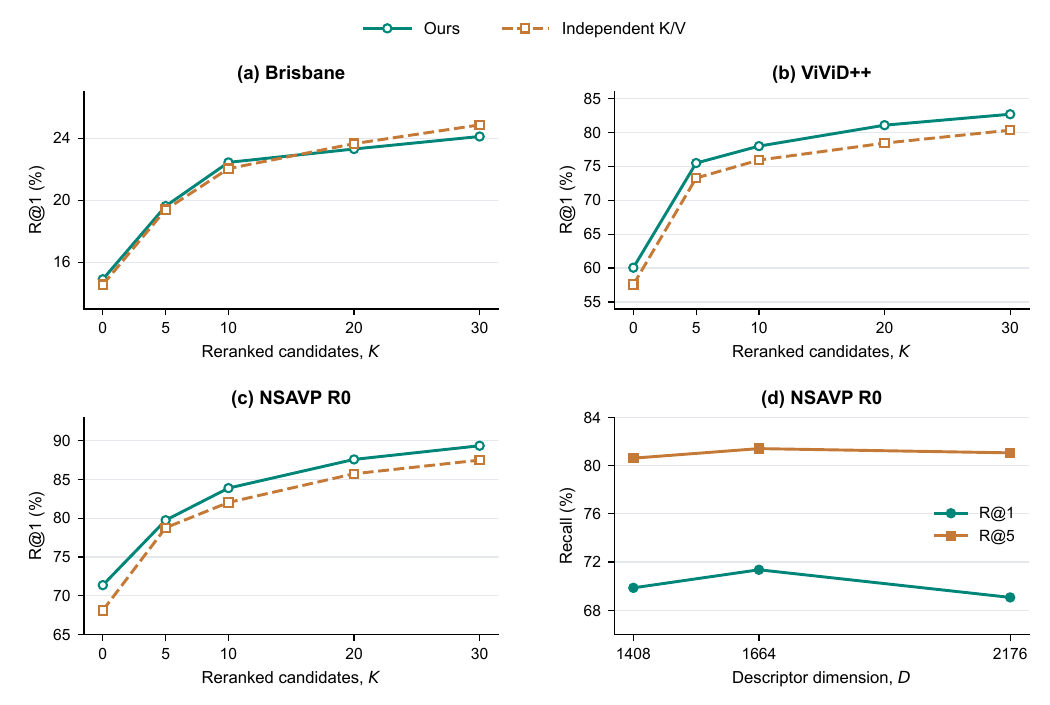}
\caption{Candidate reranking and content dimension. (a--c) R@1 against the number of reranked candidates $K$, using each retrieval model's separately trained reranker. $K=0$ denotes evaluation without reranking. (d) R@1 and R@5 against the total retrieval descriptor dimension on NSAVP Route 0, evaluated without reranking. All panels use fixed daytime RGB maps and recall over all queries.}
\label{fig:supp_budget}
\end{figure}

\end{document}